\documentclass[runningheads]{llncs}

\usepackage[T1]{fontenc}
\usepackage{graphicx}
\usepackage{microtype}
\usepackage{amsmath,amssymb}   
\usepackage{booktabs}
\usepackage{multirow}
\usepackage{array}
\usepackage{xcolor}
\usepackage[hidelinks]{hyperref}

\graphicspath{{figures/}}
\newif\ifanonymous
\anonymousfalse     

\newif\ifshowtodos
\showtodosfalse

\ifshowtodos
  \newcommand{\todo}[1]{{\color{red}[TODO: #1]}}
\else
  \newcommand{\todo}[1]{}
\fi

\begin{document}

\title{Agentic Proofreading for Live-Cell Microscopy Tracking}
\titlerunning{Agentic Proofreading for Live-Cell Microscopy Tracking}

\ifanonymous
  \author{Anonymous Author(s)}
  \authorrunning{Anonymous et al.}
  \institute{Anonymous Institution}
\else
  \author{Yu~Zhou\inst{1,2} \and
          Justin~Sonneck\inst{1,2} \and
          Hang~Yin\inst{1} \and
          Lukas~Johanns\inst{1} \and
          Matthias~Gunzer\inst{1,3} \and
          Jianxu~Chen\inst{1,4,*}}
  \authorrunning{Y. Zhou et al.}
  \institute{Leibniz-Institut f\"ur Analytische Wissenschaften -- ISAS -- e.V., Dortmund, Germany \and
    Faculty of Computer Science, Ruhr University Bochum, Bochum, Germany \and
    Institute for Experimental Immunology and Imaging, University Hospital Essen, University of Duisburg-Essen, Essen, Germany \and
    Faculty of Medicine, University of Duisburg-Essen, Essen, Germany\\
    $^{*}$Corresponding author: \email{jianxu.chen@isas.de}}
\fi

\maketitle

\begin{abstract}
Live-cell tracking in time-lapse microscopy is an essential task in modern biomedicine for studying cell migration, proliferation, and lineage dynamics. Yet mainstream analysis software still relies predominantly on a two-stage segmentation-then-linking pipeline. In practice, upstream segmentation errors such as merged cells, split fragments, and missed detections directly trigger downstream linking and division failures that even error-aware linking algorithms alone cannot fully resolve. Reliable tracking therefore remains a human-in-the-loop process, in which researchers iteratively retrain segmentation models, manually compare linking algorithms, and correct remaining errors by hand. To help experts reduce the tedious manual proofreading required in live-cell tracking, we introduce a vision-language model (VLM) agent framework that repairs initial tracking outputs by jointly resolving segmentation, linking, and division errors. Our contribution is three-fold. (1) Method: we build an agentic repair harness that equips a VLM with tools to actively inspect cell morphology and motion trajectories and directly correct tracking errors. (2) Benchmark: we construct a multi-collection tracking-repair benchmark to systematically evaluate how current VLMs handle tracking errors across imaging modalities and cell types. (3) Model: we fine-tune a compact open-weight VLM for local deployment that narrows the gap to proprietary frontier models and generalizes to unseen datasets. We hope this work helps close the last mile between automated cell tracking and reliable downstream quantitative interpretation in biomedical studies.

\end{abstract}

\section{Introduction}
\label{sec:intro}

Cell tracking in live-cell microscopy is essential for many quantitative biomedical studies, such as immune migration~\cite{cibir2023complexeye}, tissue development, and microbial colony growth~\cite{seiffarth2025toiam}. Although deep learning enables improved performance in segmentation~\cite{stringer2021cellpose,pachitariu2025cellposesam} and tracking~\cite{gallusser2024trackastra,bragantini2025ultrack,kaiser2025mamht}, challenging conditions still exist, such as low contrast, crowded touching cells, and rapid motion~\cite{maska2023ctc}. Most pipelines treat segmentation and linking as separate stages, yet mistakes in segmentation propagate directly into downstream linking. Optimizing a linking algorithm on fixed masks therefore cannot fix upstream segmentation mistakes.

In practice, obtaining reliable tracks still requires tedious human-in-the-loop iteration. Researchers often retrain segmentation models on manually corrected frames, test different linking algorithms or parameters, and proofread remaining errors manually. Existing tools address only part of this burden. Global and multi-hypothesis trackers~\cite{magnusson2015viterbi,bragantini2025ultrack,kaiser2025mamht} improve assignment over candidate detections but remain bound to upstream masks. Error-prediction and interactive curation tools~\cite{doncilapop2025needles,betjes2025organoidtracker,chang2026tui} speed up manual review, but still leave corrections to human operators. Automated refiners either apply fixed graph rules within their own tracker~\cite{loeffler2021kitge} or rely on shape-specific heuristics that leave most mask errors uncorrected~\cite{ahmadi2025trackrefiner}.

Here, we propose an agentic framework that automates cell tracking proofreading and jointly repairs segmentation, linking, and division errors on top of existing trackers. An intuitive observation is that a human expert rarely judges a tracking error from one static frame. Instead, an annotator scrolls back and forth across neighboring frames, zooms in on touching boundaries, redraws a missing or merged mask when needed, and confirms that the updated trajectories look physically plausible. We encode this observation into an interactive agent harness (Fig.~\ref{fig:overview}). Starting from a candidate tracking error, a vision-language model (VLM) actively gathers visual, motion, and lineage cues through lightweight tools, invokes SAM~2~\cite{ravi2025sam2} whenever a mask must be added or refined, and applies mask, link, or division updates that the harness verifies automatically before accepting. In parallel, we build a tracking-repair benchmark across diverse imaging modalities and error types to systematically evaluate how current VLMs resolve tracking defects while accounting for both fixed targets and unintended side effects. Furthermore, we fine-tune a compact open-weight VLM via supervised trajectories and on-policy preference optimization into a local proofreader that avoids API costs while approaching proprietary frontier models. 


\section{Related Work}
\label{sec:related}

\paragraph{Cell tracking pipelines.} Most deployed pipelines still follow tracking-by-detection, pairing segmentation models such as Cellpose~\cite{stringer2021cellpose} and Cellpose-SAM~\cite{pachitariu2025cellposesam} with a separate tracker. Earlier trackers rely on linear assignment or motion and appearance models~\cite{jaqaman2008lap,tinevez2017trackmate,ershov2022trackmate7,ulicna2021btrack,cuny2022fingerprints}, while newer learned trackers predict associations with CNN, graph, or transformer models~\cite{pineda2023magik,schwartz2024caliban,gallusser2024trackastra,bragantini2026hoct,kunzmann2026bacteria,andreani2026delta3}. To reduce brittle frame-to-frame choices, global and multi-hypothesis methods optimize over longer temporal windows or segmentation hierarchies~\cite{magnusson2015viterbi,bragantini2024ultrametric,bragantini2025ultrack,kaiser2025mamht,xu2026consttrack}, and joint or SAM-based video trackers couple detection and linking in a single pass~\cite{loeffler2022embedtrack,oconnor2025celltractr,song2026cellaspoint,luo2026wslcelldino,chen2025sam4ct}. Even with these advances, challenging scenes still leave coupled segmentation and tracking errors that are difficult to resolve in a single pass. Rather than improving upstream trackers, our approach works downstream to inspect and repair residual errors interactively.

\paragraph{Proofreading tools and vision-language agents.} Tracking errors remain common in practice. Several tools accelerate manual curation by ranking suspicious links or divisions for human review~\cite{doncilapop_tracktour,doncilapop2025needles,betjes2025organoidtracker} or by pairing global tracking with interactive correction interfaces~\cite{chang2026tui}. Automated methods move beyond flagging by editing outputs directly. KIT-GE~\cite{loeffler2021kitge} corrects segmentation errors with fixed rules inside its own tracking graph rather than repairing arbitrary upstream trackers from image evidence, while TrackRefiner~\cite{ahmadi2025trackrefiner} refines links on rod-shaped bacteria using shape-specific rules and per-movie classifiers while leaving most mask errors uncorrected. Vision-language models offer a more general way to reason over raw microscopy images. Recently, CellTrack-Bench~\cite{theodoro2026celltrackbench} evaluated VLMs on two-frame correspondence, and Automahout~\cite{sugawara2026automahout} used an agent to build tracking workflows from scratch with rule-based lineage cleanup. Neither repairs residual errors in an arbitrary tracker's output case by case from visual evidence. 

\paragraph{Benchmarks and diagnostic evaluation.}
Existing cell-tracking benchmarks focus on evaluating end-to-end trackers rather than post-hoc repair. Standard suites such as the Cell Tracking Challenge~\cite{maska2023ctc} and domain-specific collections for mammalian cells and nuclei~\cite{anjum2020ctmc,zargari2023deepsea,schwartz2024caliban,cibir2023complexeye}, yeast and bacteria~\cite{padovani2022acdc,versari2017cellstar,seiffarth2025toiam}, and low-frame-rate imaging~\cite{gachloo2025lowframerate,gachloo2026lfct} rank whole pipelines with aggregate scores such as TRA/AOGM~\cite{matula2015tra} or HOTA/CHOTA~\cite{luiten2021hota,kaiser2025chota}. While effective for comparing upstream algorithms, a single scalar score cannot show whether a local edit actually resolved the flagged defect or quietly broke neighboring tracks. 

\section{Method}
\label{sec:method}

\subsection{Agentic Repair Harness}
\label{subsec:harness}

\begin{figure}[!tb]
  \centering
  \includegraphics[width=0.92\linewidth]{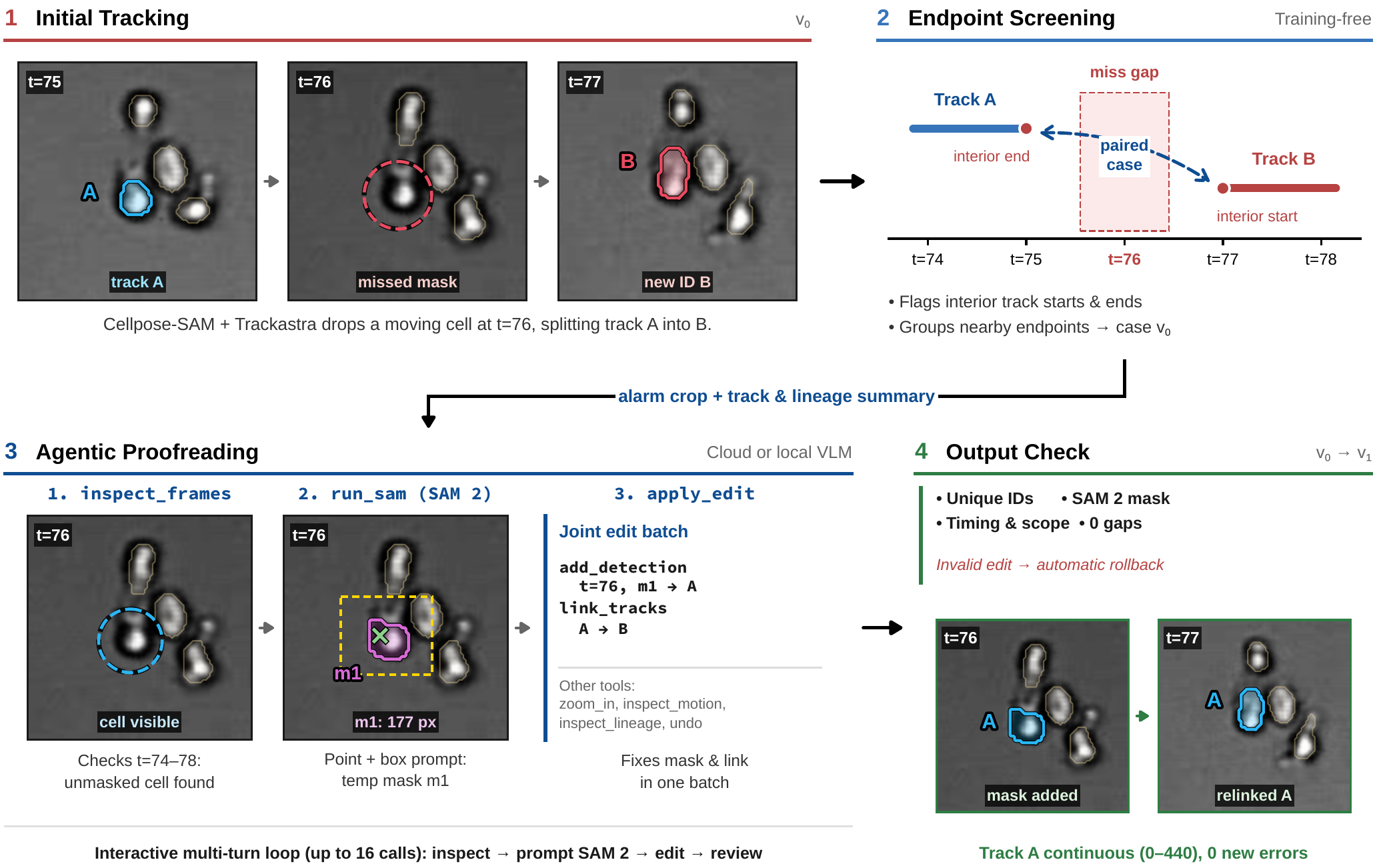}
  \caption{Overview of our agentic tracking-repair framework on a real brightfield case. \textbf{1:} The initial tracker misses a moving cell at \(t=76\), breaking track \(\text{A}\) into \(\text{B}\). \textbf{2:} Endpoint screening pairs the interior track end and start into a repair case at \(v_0\). \textbf{3:} The VLM inspects gap frames (\texttt{inspect\_frames}), prompts SAM~2 (\texttt{run\_sam}) for mask \texttt{m1}, and submits a joint mask-and-link edit (\texttt{apply\_edit}). \textbf{4:} Validity checks verify the batch and commit \(v_0\!\to\!v_1\), restoring track \(\text{A}\) with zero new errors.}
  \label{fig:overview}
\end{figure}

Our repair harness operates in two stages (Fig.~\ref{fig:overview}): training-free endpoint screening groups suspicious track defects into local repair cases, and a VLM agent inspects each case and applies verified edits.

\paragraph{Initial tracking and candidate error detection.} The harness operates on standard tracking outputs comprising per-frame instance masks, cell trajectories, and optional mother--daughter division links (Section~\ref{sec:experiments}). In two-stage pipelines, most tracking defects leave unexpected track starts or ends inside the field of view. Rather than training a dataset-specific error detector, we flag these interior endpoints directly from the tracking output (Fig.~\ref{fig:overview}), pair nearby ends and starts in space and time as candidate breaks while keeping linked divisions together, and group connected defects along a track into a single repair case. Although some errors leave no interior endpoint (such as clean identity swaps), this training-free screener transfers directly across unseen datasets and can be paired with alternative detectors whenever needed.

\begin{figure}[!tb]
  \centering
  \includegraphics[width=0.86\linewidth]{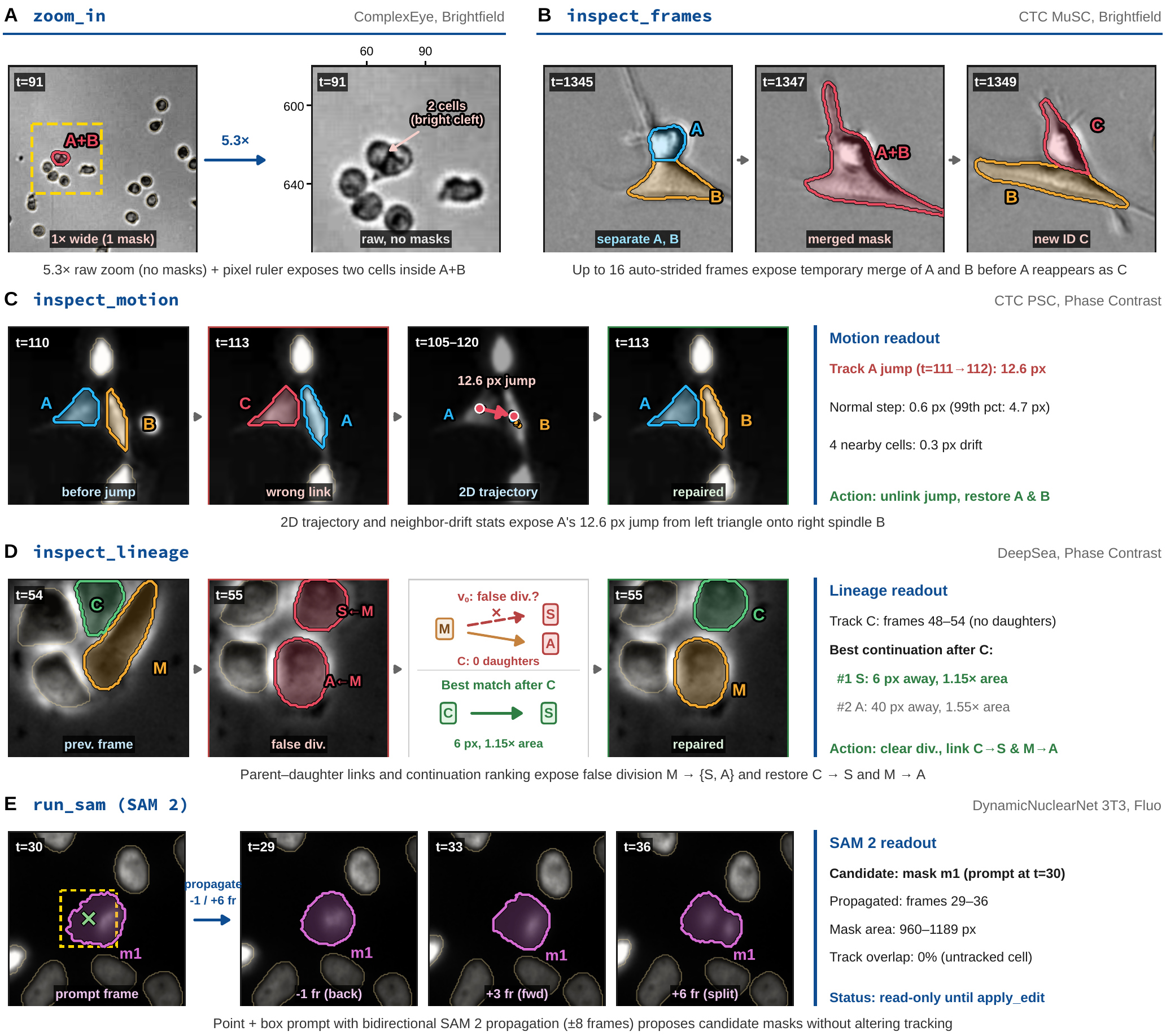}
  \caption{Real-case outputs of five inspection tools across different data. \textbf{A:} \texttt{zoom\_in} magnifies a ComplexEye merge without outlines alongside a pixel ruler to reveal the cell boundary. \textbf{B:} \texttt{inspect\_frames} shows a CTC MuSC contact merge across frames. \textbf{C:} \texttt{inspect\_motion} plots trajectories and neighbor drift to expose a CTC PSC wrong link. \textbf{D:} \texttt{inspect\_lineage} ranks continuations to expose a DeepSea false division. \textbf{E:} \texttt{run\_sam} propagates a SAM~2 mask (\texttt{m1}) bidirectionally in DNN without altering links.}
  \label{fig:tools}
\end{figure}

\paragraph{Agentic tool calling and tracking correction.} Mirroring how human experts proofread tracks, we equip the VLM with six tools: five read-only inspection tools (Fig.~\ref{fig:tools}) and one editing tool. The inspection tools let the agent browse neighboring frames (\texttt{inspect\_frames}), magnify ambiguous contacts (\texttt{zoom\_in}), review trajectory and neighbor motion cues (\texttt{inspect\_motion}), check candidate continuations and parent--daughter links (\texttt{inspect\_lineage}), and prompt SAM~2~\cite{ravi2025sam2} to propagate candidate masks without modifying the tracking (\texttt{run\_sam}). All updates go through a single batch editing tool (\texttt{apply\_edit}) supporting mask, link, and division edits (with undo). Rendered views preserve frame indices, pixel rulers, and track IDs so the VLM can accurately ground spatial locations and cell identities.


For each flagged repair case, the agent starts from tracking state \(v_0\) with a local crop and brief summary of the flagged tracks, and iteratively calls tools to inspect and repair the scene. To keep the VLM focused on visual reasoning rather than manual mask drawing, mask proposals are delegated to SAM~2, and every \texttt{apply\_edit} batch is checked automatically for ID uniqueness, valid SAM~2 mask provenance, and local lineage consistency before taking effect. Invalid batches are rolled back with diagnostic feedback, while valid edits commit an updated state and summary for verification. Because edits are structured and localized, verified non-conflicting repairs from separate cases compose cleanly onto a shared movie tracking. Fig.~\ref{fig:trace} shows a four-step false-division repair in CTC~02, where the tracker wrongly splits track \(\text{A}\) into \(\{\text{C}, \text{D}\}\) beside an ending neighbor \(\text{B}\). Using frame, motion, and zoom checks, the agent confirms two separate cells and relinks \(\text{A}\!\to\!\text{C}\) and \(\text{B}\!\to\!\text{D}\) in one verified batch.

\subsection{Benchmark Construction and Error Taxonomy}
\label{subsec:benchmark}

\begin{figure}[!bt]
  \centering
  \includegraphics[width=0.86\linewidth]{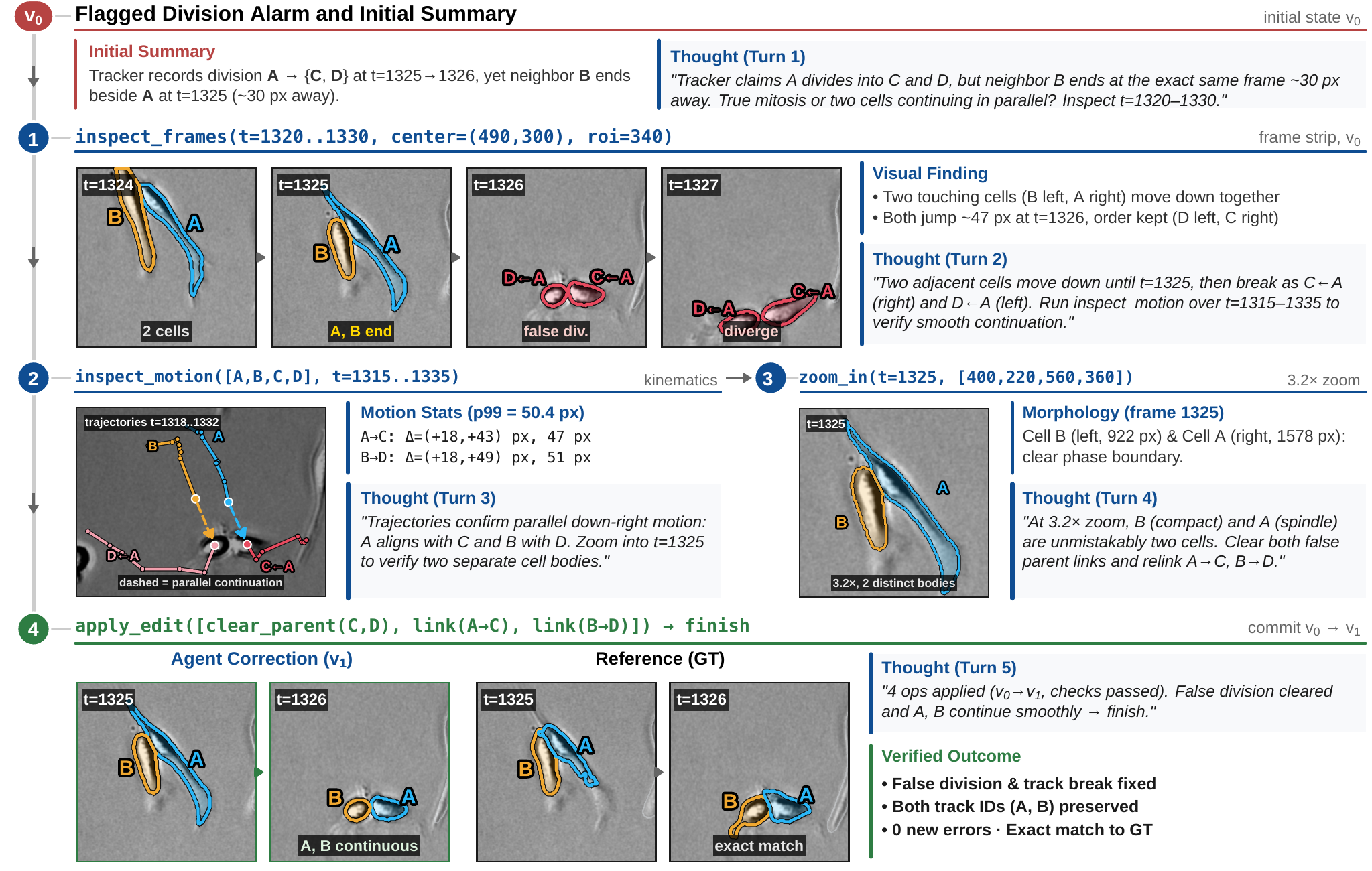}
  \caption{Complete multi-tool repair trace on a CTC~02 \texttt{BF-C2DL-MuSC} false-division case (labels \(\text{A}\text{--}\text{D}\) denote tracker IDs). Across four tool calls (\textbf{Steps~1--4}), the agent gathers frame, motion, and magnified boundary evidence before committing one verified edit batch (\(v_0\!\to\!v_1\)) matching ground truth with zero introduced errors.}
  \label{fig:trace}
\end{figure}

We build a multi-collection tracking-repair benchmark spanning diverse modalities, cell morphologies, and densities (Table~\ref{tab:datasets}). Each \textbf{repair case} is a local spatio-temporal event flagged by endpoint screening, defined by a frame window, spatial crop, and focus tracks. Because scalar metrics such as CTC SEG and TRA~\cite{maska2023ctc,matula2015tra} combine diverse failure modes into a single number, we score every repair case with an \textbf{event-level error taxonomy}. A predicted mask is matched to a reference mask whenever their overlap exceeds half the area of the smaller mask (allowing many-to-many matches), and consecutive defect frames are grouped into whole-field \textbf{error events} across six categories: \textbf{merge} (multiple cells under one mask), \textbf{split} (one cell fragmented into multiple masks), \textbf{miss} (an undetected cell), \textbf{artifact} (a mask on non-cell debris), \textbf{break} (one cell restarting under a new ID, allowing an unmasked gap), and \textbf{wrong link} (a track jumping onto a neighbor, with an identity exchange counting as two). Dividing datasets add \textbf{missed division} (an unlinked daughter) and \textbf{false division} (a spurious split link, \(\pm 1\)-frame tolerance), and border-margin cells are excluded (e.g., Figs.~\ref{fig:overview}--\ref{fig:trace}).

Errors are compared before and after editing by reference cell identity and frame range independently of tracker IDs. Across \(N\) evaluated repair cases (\(i = 1,\dots,N\)), initial errors in case \(i\)'s window and focus tracks form its \textbf{target errors} \(\mathcal{T}_i\), so a case can carry one, multiple coupled (e.g., two daughters of a missed division), or zero targets (\(|\mathcal{T}_i|=0\), a false-alarm control). With \(T = \sum_{i=1}^{N} |\mathcal{T}_i|\) total targets, let \(r_i \in \mathbb{Z}\) in \([0, |\mathcal{T}_i|]\) count resolved targets in \(\mathcal{T}_i\) and \(N_{\text{new}}^{(i)}\) count newly introduced error events anywhere in the field. We evaluate three metrics:
\begin{equation}
  \begin{gathered}
    \text{Target Removal} = \frac{1}{T}\sum_{i=1}^{N} r_i, \qquad
    \text{Introduced Errors} = \sum_{i=1}^{N} N_{\text{new}}^{(i)}, \\
    \text{Clean Cases} = \frac{1}{N}\sum_{i=1}^{N} \mathbb{I}\big[r_i = |\mathcal{T}_i| \text{ and } N_{\text{new}}^{(i)} = 0\big].
  \end{gathered}
  \label{eq:metrics}
\end{equation}
On a false-alarm control (\(|\mathcal{T}_i|=0\)), \(r_i=|\mathcal{T}_i|\) holds automatically, so the case is counted as clean if and only if no new errors are introduced anywhere in the field. We also report mean tool calls and input context per case.

\begin{table}[!bt]
\caption{Overview of the seven benchmark collections, listing modality, division status, movie split (train/test), length, density, and repair case split (SFT/DPO train / test).}
\label{tab:datasets}
\centering
\scriptsize
\setlength{\tabcolsep}{1.8pt}
\begin{tabular}{@{}lllrrrr@{}}
\toprule
Collection & Modality & Div. & Movies & Frames & Cells/fr & Cases \\
\midrule
\multicolumn{7}{@{}l}{\textit{In-distribution collections}} \\
ComplexEye~\cite{cibir2023complexeye} & Brightfield (immune) & No & 10 / 3 & 428--445 & 102--242 & 937 / 173 \\
CTC~01/02~\cite{maska2023ctc} & Multi-modal (10 types) & Yes & 10 / 10 & 30--1764 & 10--350 & 185 / 76 \\
DeepSea~\cite{zargari2023deepsea} & Phase contrast & Yes & 39 / 9 & 18--500 & 24 & 131 / 52 \\
DynamicNuclearNet~\cite{schwartz2024caliban} & Fluorescence nuclei & Yes & 96 / 34 & 42--71 & 91 & 142 / 56 \\
TOIAM~\cite{seiffarth2025toiam} & Phase contrast (rods) & Yes & 3 / 2 & 520 & 150--300 & 34 / 30 \\
\midrule
\multicolumn{7}{@{}l}{\textit{Zero-shot OOD collections}} \\
\emph{B.~subtilis}~\cite{kunzmann2026bacteria} & Brightfield (spores) & Yes & 0 / 43 & 49--190 & 1--71 & 0 / 136 \\
EpiCure~\cite{letort2026epicure} & Fluorescence (epithelium) & Yes & 0 / 9 & 60 & 292--475 & 0 / 124 \\
\midrule
\textbf{Total (7 collections)} & -- & -- & \textbf{158 / 110} & -- & -- & \textbf{1429 / 647} \\
\bottomrule
\end{tabular}
\end{table}

\subsection{Local Model Fine-Tuning}
\label{subsec:training}

Running proprietary VLMs at scale is expensive. To make automated proofreading practical locally, we post-train an open-weight model, Qwen3.8-27B~\cite{qwen2026qwen38}, in two complementary stages. First, \textbf{supervised fine-tuning (Agent-SFT)} aims to establish the repair capability ceiling, training on 1,045 clean, unambiguous repair trajectories across the training splits, combining frontier teacher demonstrations (e.g., GPT-6.2 Sol~\cite{openai2026gpt62sol}) with a subset of manually and script-corrected trajectories. All trajectories use a uniform non-reasoning format to teach concise inspection, valid edit syntax, and multi-step editing cleanly. Second, \textbf{on-policy direct preference optimization (Agent-DPO)}~\cite{rafailov2023dpo} aims to turn multi-step skills into reliable single-pass decisions. It teaches the model to prefer clean, complete repair trajectories over flawed ones that leave errors unfixed, introduce new mistakes, or unnecessarily edit false alarms. Across 1,391 training cases, we sample four free rollouts per case from Agent-SFT and score each rollout \(\tau\) with
\begin{equation}
  R(\tau) = \rho_{\text{target}}(\tau) + N_{\text{fixed}}(\tau) - N_{\text{new}}(\tau) - 0.1\,N_{\text{fail}}(\tau) - 0.5\,\mathbb{I}[\neg\text{finished}(\tau)],
  \label{eq:reward}
\end{equation}
where \(\rho_{\text{target}}\) is the fraction of target items removed (or \(1\) on a false-alarm control with zero new errors), \(N_{\text{fixed}}\) and \(N_{\text{new}}\) count fixed and introduced error events across the field, \(N_{\text{fail}}\) counts rejected tool calls, and \(\mathbb{I}[\neg\text{finished}(\tau)]\) equals \(1\) if the rollout runs out of calls without calling \texttt{finish} and \(0\) otherwise. We pair high-scoring positive rollouts (finishing cleanly with no new errors) against lower-scoring flawed ones. Because free rollouts can all fail on hard cases and yield no clean positive example, we also apply shared-prefix preference branching~\cite{lai2024stepdpo,xiong2024ipr,putta2024agentq} right before the first edit, where we fix an initial inspection prefix and sample multiple student continuations from that exact point. Branching from a teacher's inspection history gives the student clear visual evidence so it can generate valid positive continuations on hard cases, while branching from the student's own prefix holds the observation context fixed so the contrast focuses on the edit.

\section{Experimental Setup}
\label{sec:experiments}

\paragraph{Datasets and evaluation splits.}
Table~\ref{tab:datasets} summarizes the seven benchmark collections: five \textbf{in-distribution} sets with disjoint train/test splits, and two unseen \textbf{zero-shot OOD} sets testing cross-domain generalization across organisms and modalities (brightfield \emph{Bacillus subtilis} spores~\cite{kunzmann2026bacteria} and confocal fluorescence \emph{Drosophila} epithelium from EpiCure~\cite{letort2026epicure}). Neither the upstream pipeline nor our agent sees any OOD collection during training.

\paragraph{Upstream tracking and evaluation protocol.}
All data are segmented with Cellpose-SAM~\cite{pachitariu2025cellposesam} fine-tuned on subsets of the in-distribution collections (and applied zero-shot to both OOD collections) and linked with Trackastra~\cite{gallusser2024trackastra} (no-division mode on non-dividing populations and greedy division mode on dividing populations). In total (Table~\ref{tab:datasets}), we evaluate 387 in-distribution test cases (511 targets) and 260 zero-shot OOD test cases (370 targets), plus a 140-case held-out development set (four temperature-1.0 samples per case) to measure sampling reliability. We compare four local open-weight settings (Base with reasoning off, Base with low reasoning, Agent-SFT, and Agent-DPO) against three commercial cloud API models under the same harness: GPT-6.2 Sol~\cite{openai2026gpt62sol}, DeepSeek~V4.1 Flash~\cite{deepseek2026v41flash}, and GLM~5.3 Flash~\cite{zai2026glm53flash}. For whole-movie evaluation across all 110 test movies, we screen each movie for candidate errors, apply Agent-DPO's verified repairs to the full-movie tracks, and evaluate event-level errors alongside standard CTC/MOT metrics~\cite{maska2023ctc,matula2015tra,kaiser2025chota} (CHOTA, CT, BC(2), TRA, and SEG).

\paragraph{Training and inference details.}
We post-train Qwen3.8-27B~\cite{qwen2026qwen38} via LoRA~\cite{hu2022lora} (\(r=32, \alpha=64\), all linear layers). \textbf{Agent-SFT} trains for 2 epochs on 1,045 clean trajectories (1,006 train, 39 validation, LR \(10^{-4}\)). \textbf{Agent-DPO} trains for 1 epoch (95 steps, \(\beta=0.1\), RPO~\cite{pang2024rpo} \(\alpha=0.2\), LR \(5\times 10^{-5}\)) on 1,602 strictly on-policy preference pairs (1,524 train, 78 validation, combining 1,031 free-rollout and 571 branched comparisons across non-dividing and dividing collections). Unless noted, all evaluations run under the same harness at temperature~0 with a 16-call budget, local SAM~2~\cite{ravi2025sam2}, and low test-time reasoning with retained multi-turn reasoning history (served in \texttt{bfloat16} via vLLM on NVIDIA B300 GPUs).

\section{Results}
\label{sec:results}

\subsection{Multi-Collection Case-Level Benchmark}
\label{subsec:res_bench}

\begin{table}[!tb]
\caption{Case-level benchmark across all seven collections (647 cases, 881 targets). Per-collection and \emph{Overall (\%)} rows report \emph{Target Removal / Clean Cases (\%)} from Eq.~(\ref{eq:metrics}), alongside \emph{Introduced Errors} and mean tool calls. All models use low reasoning. Bold marks the best open-weight model, with GPT-6.2 Sol as reference.}
\label{tab:benchmark}
\centering
\scriptsize
\setlength{\tabcolsep}{7.5pt}
\begin{tabular}{@{}lrrr|r@{}}
\toprule
Collection & Base & Agent-SFT & Agent-DPO & GPT-6.2 Sol \\
\midrule
\multicolumn{5}{@{}l}{\textit{In-distribution collections (387 cases, 511 targets)}} \\
ComplexEye & 43.4 / 37.6 & 68.0 / 57.8 & \textbf{78.1} / \textbf{60.7} & 94.7 / 82.7 \\
CTC~02 & 45.9 / 34.2 & 50.5 / 44.7 & \textbf{61.3} / \textbf{48.7} & 77.5 / 57.9 \\
DeepSea & 61.1 / 42.3 & 68.1 / 55.8 & \textbf{72.2} / \textbf{63.5} & 81.9 / 76.9 \\
DNN & 51.3 / 26.8 & 56.6 / 33.9 & \textbf{63.2} / \textbf{44.6} & 78.9 / 55.4 \\
TOIAM~03--04 & 54.2 / 73.3 & \textbf{95.8} / \textbf{96.7} & \textbf{95.8} / 93.3 & 95.8 / 96.7 \\
\addlinespace[2pt]
\textbf{Overall (\%)} & 48.1 / 38.8 & 63.8 / 54.5 & \textbf{72.2} / \textbf{58.9} & 86.9 / 74.2 \\
Introduced Errors & \textbf{168} & 177 & 191 & 203 \\
Mean tool calls & 4.1 & \textbf{3.9} & 4.3 & 6.1 \\
\midrule
\multicolumn{5}{@{}l}{\textit{Zero-shot OOD collections (260 cases, 370 targets)}} \\
\emph{B.~subtilis} (BF) & 44.7 / 29.4 & 51.5 / 39.0 & \textbf{54.4} / \textbf{41.9} & 68.4 / 44.9 \\
EpiCure (Fluo.) & 42.1 / 29.0 & 45.7 / 35.5 & \textbf{51.2} / \textbf{41.1} & 70.1 / 63.7 \\
\addlinespace[2pt]
\textbf{Overall (\%)} & 43.5 / 29.2 & 48.9 / 37.3 & \textbf{53.0} / \textbf{41.5} & 69.2 / 53.8 \\
Introduced Errors & 141 & 130 & \textbf{111} & 113 \\
Mean tool calls & 5.2 & \textbf{4.8} & 5.2 & 6.6 \\
\midrule
\multicolumn{5}{@{}l}{\textit{All 7 collections pooled (647 cases, 881 targets)}} \\
\textbf{Overall (\%)} & 46.2 / 34.9 & 57.5 / 47.6 & \textbf{64.1} / \textbf{51.9} & 79.5 / 66.0 \\
Introduced Errors & 309 & 307 & \textbf{302} & 316 \\
Mean tool calls & 4.5 & \textbf{4.3} & 4.6 & 6.3 \\
\bottomrule
\end{tabular}
\end{table}

\begin{figure}[!b]
  \centering
  \includegraphics[width=0.92\linewidth]{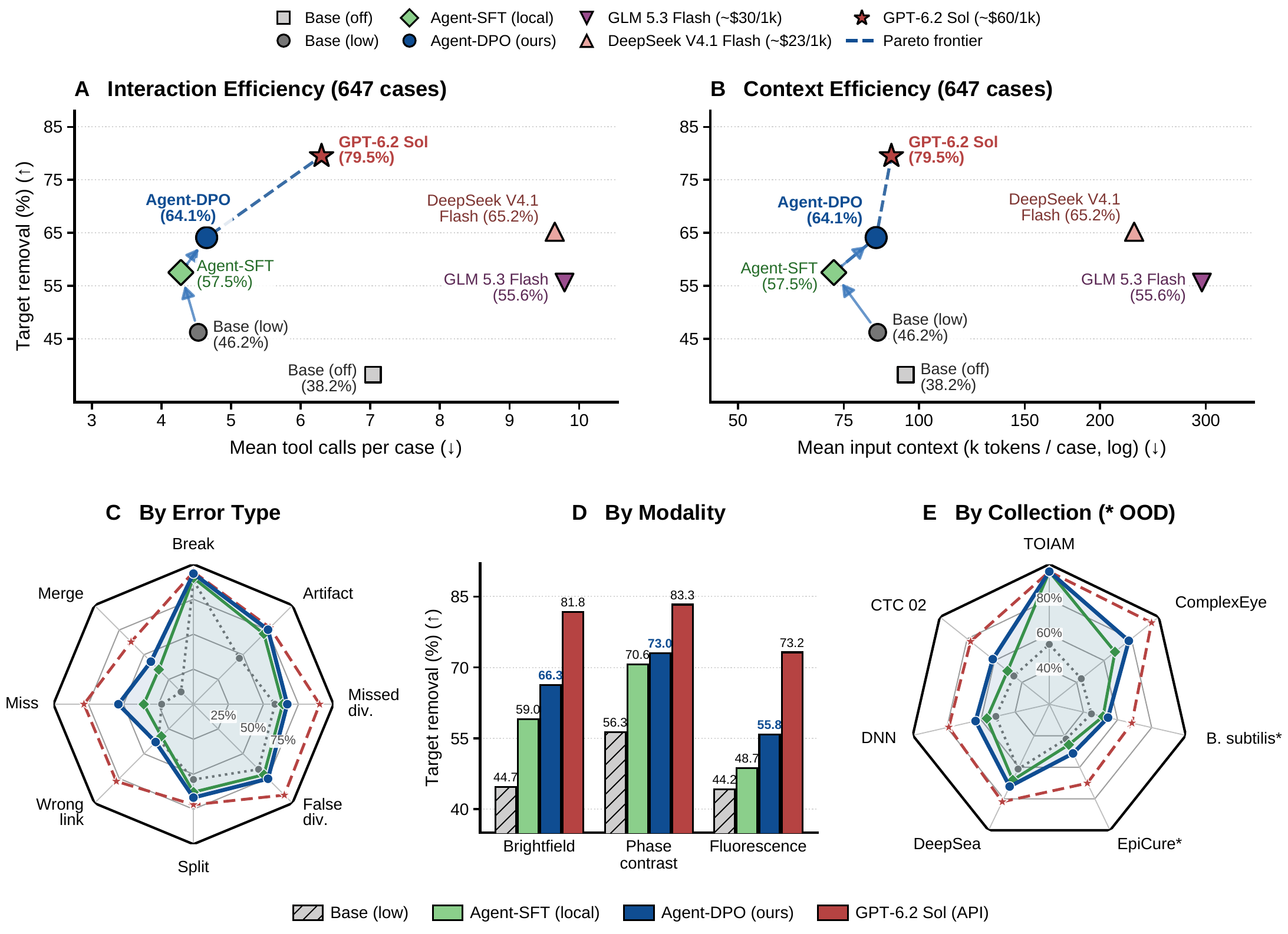}
  \caption{Accuracy--efficiency Pareto frontiers across all 647 test cases vs.\ \textbf{A:} mean tool calls and \textbf{B:} mean multimodal input context (log scale). Local \textbf{Agent-SFT} and \textbf{Agent-DPO} sit on the low-overhead frontier alongside GPT-6.2 Sol. Target removal (\%) by \textbf{C:} error category, \textbf{D:} imaging modality, and \textbf{E:} collection (\(*\) marks zero-shot OOD).}
  \label{fig:radar}
\end{figure}

\paragraph{In-distribution repair.}
Two-stage post-training yields large, consistent improvements in repair accuracy and reliability across all five in-distribution collections (Table~\ref{tab:benchmark}, top). Enabling low test-time reasoning on the base model already raises overall target removal from 38.2\% to 46.2\% (Fig.~\ref{fig:radar}A--B). Building on this baseline, \textbf{Agent-SFT} delivers a major boost in target removal (63.8\%) and clean cases (54.5\%), and \textbf{Agent-DPO} further improves to \textbf{72.2\%} target removal and \textbf{58.9\%} clean cases. Across all 387 in-distribution cases, Agent-DPO recovers 83\% of GPT-6.2 Sol's target removals and 79\% of its clean cases at zero API cost while introducing fewer new errors (191 vs.\ 203) and requiring 30\% fewer tool calls (4.3 vs.\ 6.1). Total introduced errors rise slightly relative to Base only because the fine-tuned agents split far more dense ComplexEye merges, whereas introduced errors drop on both the dividing collections and zero-shot OOD sets. Repeated sampling on the 140-case held-out development set (four temperature-1.0 runs per case) confirms reliable single-pass execution rather than sampling variance, raising the mean clean rate from 45.9\% (Base) to \textbf{71.8\%} (pass@4: 64.3\% \(\to\) 85.7\%).

\paragraph{Zero-shot out-of-distribution generalization.}
The same Base \(\to\) Agent-SFT \(\to\) Agent-DPO progression transfers directly to completely unseen organisms and imaging modalities (Table~\ref{tab:benchmark}, middle). Neither the germinating \emph{B.~subtilis} spores nor the tightly packed epithelial junctions in EpiCure resemble any training collection, yet across these 260 OOD cases \textbf{Agent-DPO} improves target removal from 43.5\% (Base) to \textbf{53.0\%} and clean cases from 29.2\% to \textbf{41.5\%}. Crucially, Agent-DPO introduces the fewest new errors of all four settings (111 vs.\ 141 for Base and 113 for GPT-6.2 Sol). On \emph{B.~subtilis}, Agent-DPO finishes nearly level with GPT-6.2 Sol in clean cases (41.9\% vs.\ 44.9\%) because Sol introduces more side effects, whereas on EpiCure Sol opens a wider clean-case lead mainly by recovering missed cells in densely packed tissues.

\paragraph{Efficiency frontier and error breakdown.}
Across all 647 cases, \textbf{Agent-SFT} and \textbf{Agent-DPO} occupy the low-overhead end of the accuracy--efficiency Pareto frontier in both tool calls and multimodal input context (Fig.~\ref{fig:radar}A--B), dominating Base and GLM~5.3 Flash and joining GPT-6.2 Sol on the frontier. DeepSeek~V4.1 Flash removes only 1.1 points more targets than Agent-DPO (65.2\% vs.\ 64.1\%) at 2.1\(\times\) the calls and 2.7\(\times\) the input context. Across all modalities, collections, and eight error categories (Fig.~\ref{fig:radar}C--E), Agent-DPO nearly matches GPT-6.2 Sol on breaks (93.3\%), artifacts (75.3\%), splits (66.7\%), and TOIAM (95.8\%), leaving wrong links (38.2\%), merges (43.0\%), and misses (53.6\%) as the main headroom.


\subsection{End-to-End Whole-Movie Proofreading}
\label{subsec:res_whole}

To verify whole-movie impact, we evaluate endpoint screening and full-movie composition across all 110 test movies (897k cell-frames, 8,823 errors).

\paragraph{Endpoint screening coverage.}
Excluding image borders within one cell diameter, our training-free interior-endpoint screener captures \textbf{91.0\%} of interior errors directly on flagged focus tracks (\textbf{97.5\%} within flagged case windows, and 82.5\% / 94.1\% full-field), transferring zero-shot to the two unseen OOD collections at \textbf{87.9\%} interior target recall (\textbf{98.1\%} by window). Recall exceeds 93\% on breaks, splits, artifacts, and both division categories, while the main blind spot is missed detections (69.8\%, where 70.0\% of unflagged interior misses are cells never detected on any frame and thus produce no track endpoint). Screening is also highly selective, flagging only \textbf{7.52 events per 1,000 cell-frames}, with 90.8\% true errors, 8.1\% clean divisions, and just \textbf{1.0\% false alarms}.

\begin{figure}[!tb]
  \centering
  \includegraphics[width=0.8\linewidth]{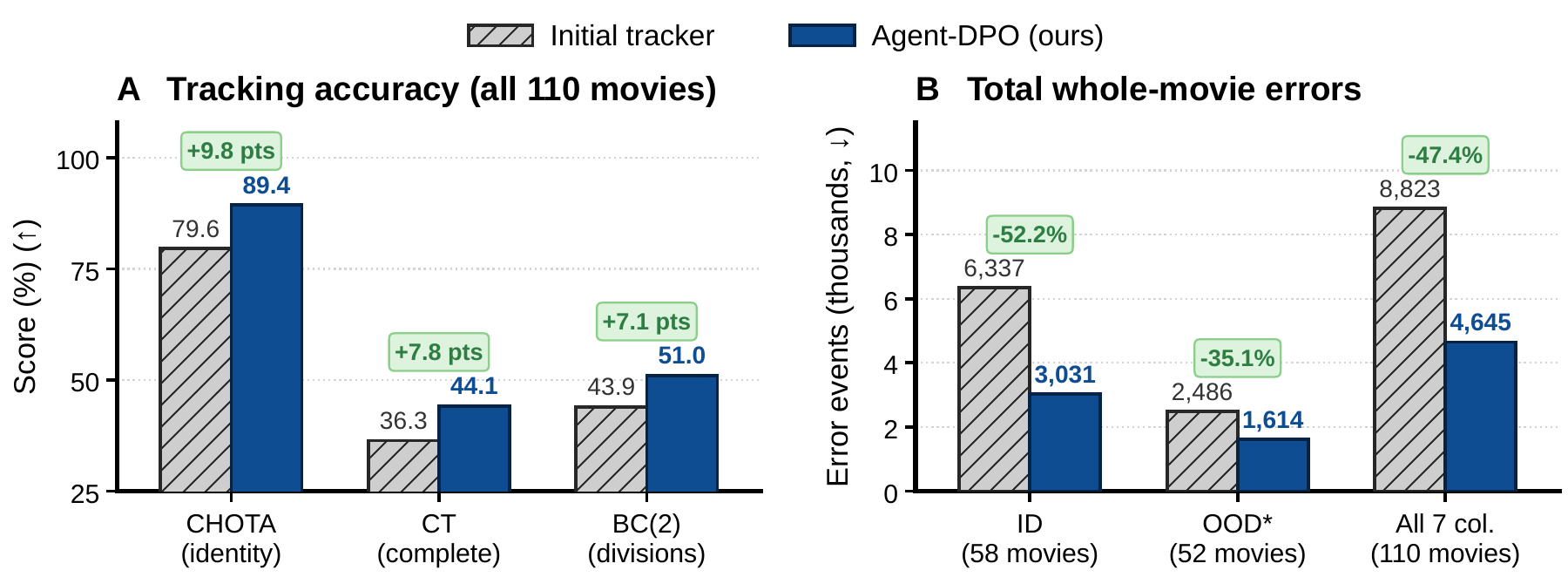}
  \caption{End-to-end whole-movie proofreading on all 110 test movies (valid under \texttt{py-ctcmetrics}). \textbf{A:} Mean CHOTA, CT, and BC(2) before/after Agent-DPO (all \(p < 10^{-4}\)). \textbf{B:} Total errors for ID (58), OOD (\(*\), 52), and all 110 movies.}
  \label{fig:whole_movie}
\end{figure}

\paragraph{Whole-movie tracking gains.}
Composing Agent-DPO's verified repairs onto full movies yields clear net improvements across standard tracking metrics (Fig.~\ref{fig:whole_movie}). Whereas single-case scoring counts every local side effect in isolation, full-movie composition resolves shared defects across overlapping windows and cleans up neighboring fragments. Across all 110 movies, \textbf{Agent-DPO} cuts total errors nearly in half (8,823 \(\to\) \textbf{4,645}, \textbf{-47.4\%}, improving 102 of 110 movies and regressing on only 2, Wilcoxon \(p\!=\!2.0\times 10^{-18}\)), with large reductions on both in-distribution (-52.2\%) and zero-shot OOD (-35.1\%) collections. On Cell Tracking Challenge and MOT metrics~\cite{maska2023ctc,kaiser2025chota}, Agent-DPO raises mean \textbf{CHOTA} from 79.6\% to \textbf{89.4\%} (+9.8 points, improving 99 of 110 movies, \(p\!=\!1.3\times 10^{-17}\)), \textbf{CT} (error-free complete tracks) from 36.3\% to \textbf{44.1\%} (+7.8 points, \(p = 4.0\times 10^{-15}\)), and \textbf{BC(2)} (division F1) from 43.9\% to \textbf{51.0\%} (+7.1 points overall and +17.5 points in-distribution, \(p\!=\!7.2\!\times\! 10^{-5}\)), with consistent gains in TRA (+4.2 points) and SEG (+2.2 points).

\subsection{Ablation Studies}
\label{subsec:res_ablation}

\paragraph{Effectiveness of harness.} We compare our harness against a general coding agent (Codex CLI~\cite{openai2026codexcli}) on 40 stratified cases with DeepSeek~V4.1 Flash (Table~\ref{tab:ablation}, top). On raw files, Codex writes ad-hoc scripts, timing out on 22/40 cases (20\,min limit) while removing only 37.0\% of targets at 8.8\(\times\) the tokens. Wrapping our tools as a CLI skill eliminates timeouts and matches our clean rate, confirming that domain tools drive most gains, yet our dedicated harness still removes more targets (64.8\% vs.\ 61.1\%) with fewer side effects (15 vs.\ 22), 3.6\(\times\) fewer calls, and 2.9\(\times\) fewer tokens.

\paragraph{Ablation of tools.} Leave-one-out ablations of Agent-DPO across all 647 cases clarify each tool's role (Table~\ref{tab:ablation}, middle). Disabling all inspection tools drops clean cases from 51.9\% to 31.8\%, and removing \texttt{run\_sam} alone causes nearly the entire drop (32.6\%, 377 new errors), since without new masks the agent can rarely recover missed cells (1.8\% vs.\ 53.6\%) or bridge missing-frame gaps (8/95 vs.\ 76/95). Each diagnostic tool also plays a distinct role: dropping \texttt{inspect\_motion} or \texttt{zoom\_in} reduces clean cases by about 3 points and adds 36--60 new errors on wrong links, false divisions, and contact merges, while dropping \texttt{inspect\_lineage} raises side effects (339 vs.\ 302) and hurts false-division repair (69.9\% vs.\ 75.3\%). Removing \texttt{inspect\_frames} preserves accuracy only by substituting 5.9\(\times\) more \texttt{zoom\_in} calls (2.36 vs.\ 0.40), raising total calls by 20\% and side effects.

\paragraph{Non-agentic correction.}
To test non-agentic correction, we evaluate KIT-GE~\cite{loeffler2021kitge}, a global graph-based tracker with automated error correction, on the same Cellpose-SAM masks across all 647 cases (Table~\ref{tab:ablation}, bottom). Scored on the same target windows, KIT-GE resolves many pure linking errors (69.5\% of breaks, 72.6\% of false divisions, and 58.8\% of wrong links vs.\ Agent-DPO's 38.2\%), confirming the value of global re-linking on fixed masks. Without pixel inspection to edit masks, however, it misses most segmentation-driven defects, removing only 7.2\% of artifacts, 20.9\% of misses, 24.0\% of merges, and 34.6\% of splits (vs.\ 75.3\%, 53.6\%, 43.0\%, and 66.7\% for Agent-DPO). Moreover, re-tracking from scratch adds 2,054 new errors (13.3\% vs.\ 51.9\% clean) and increases whole-movie errors on six of seven collections.

\begin{table}[!tb]
\caption{Harness, tool, and non-agentic ablations. \textbf{Top:} Our harness vs.\ Codex CLI on 40 stratified cases (54 targets, DeepSeek~V4.1 Flash). \textbf{Middle:} Leave-one-out tool ablation of Agent-DPO across all 647 cases (881 targets). \textbf{Bottom:} Non-agentic KIT-GE~\cite{loeffler2021kitge} re-tracking on the same Cellpose-SAM masks (647 cases).}
\label{tab:ablation}
\centering
\scriptsize
\setlength{\tabcolsep}{4.2pt}
\begin{tabular}{@{}lrrrrr@{}}
\toprule
Variant & \shortstack[r]{Target\\Removal (\%)} & \shortstack[r]{Clean\\Cases (\%)} & \shortstack[r]{Introduced\\Errors} & Calls & Input (k) \\
\midrule
\multicolumn{6}{@{}l}{\textit{Harness comparison (40 cases, DeepSeek~V4.1 Flash)}} \\
Coding agent & 37.0 & 42.5 & \textbf{6} & 55.8 & 1,836 \\
Coding agent + our tools (skill) & 61.1 & \textbf{52.5} & 22 & 32.5 & 598 \\
\textbf{Our repair harness} & \textbf{64.8} & \textbf{52.5} & 15 & \textbf{9.1} & \textbf{209} \\
\midrule
\multicolumn{6}{@{}l}{\textit{Leave-one-out tool ablation (647 cases, Agent-DPO)}} \\
\textbf{Full harness} & 64.1 & 51.9 & 302 & 4.6 & 85 \\
No inspection tools & 45.7 & 31.8 & 299 & 1.0 & 14 \\
w/o \texttt{run\_sam} & 55.2 & 32.6 & 377 & 3.2 & 53 \\
w/o \texttt{inspect\_motion} & 62.9 & 48.8 & 338 & 4.6 & 82 \\
w/o \texttt{zoom\_in} & 62.2 & 49.1 & 362 & 4.5 & 83 \\
w/o \texttt{inspect\_lineage} & 64.9 & 51.5 & 339 & 4.7 & 85 \\
w/o \texttt{inspect\_frames} & 65.8 & 52.2 & 315 & 5.6 & 81 \\
\midrule
\multicolumn{6}{@{}l}{\textit{Non-agentic baseline (647 cases, 881 targets)}} \\
\textbf{Agent-DPO (ours)} & \textbf{64.1} & \textbf{51.9} & \textbf{302} & 4.6 & 85 \\
KIT-GE~\cite{loeffler2021kitge} & 40.7 & 13.3 & 2,054 & -- & -- \\
\bottomrule
\end{tabular}
\end{table}

\section{Discussion, Limitations, and Future Work}
\label{sec:conclusion}

In this work, we introduced an agentic repair harness for cell tracking, a multi-collection repair benchmark, and a locally deployable open-weight VLM proofreader. Across diverse imaging modalities and unseen organisms, coupling VLM reasoning with dedicated visual, motion, and segmentation tools enables reliable end-to-end proofreading.

Three limitations motivate future work. First, our harness currently operates on 2D time-lapse microscopy, so extending it to 3D+t volumetric imaging will require multi-plane inspection views and 3D mask editing. Second, although training-free interior endpoint screening captures most tracking defects, it cannot flag clean identity swaps between touching cells that create no track endpoint, making motion- or appearance-based link checks an important next step. Third, whole-movie proofreading on very dense or noisy recordings still incurs substantial compute cost, where distilling smaller, faster VLMs or routing routine defects to lightweight policies offers a practical path toward rapid deployment. We hope this work paves the way for practical multimodal agents that reduce manual proofreading and enable more scalable, reliable cell dynamic analysis across time-lapse microscopy.


\clearpage
\bibliographystyle{splncs04}
\bibliography{references}

\end{document}